\documentclass[10pt,twocolumn,letterpaper]{article}

\usepackage[pagenumbers]{cvpr}

\usepackage{booktabs}
\usepackage{multirow}
\usepackage{graphicx}
\usepackage{amssymb}

\usepackage{caption}

\newcommand{\ours}{\textit{YOYO}}

\usepackage{caption}

\usepackage{algorithm}
\usepackage{algpseudocode}

\usepackage{capt-of} 

\usepackage{pifont}
\usepackage{xcolor}
\usepackage{colortbl}
\usepackage{makecell}

\definecolor{oursrow}{RGB}{237,231,246}

\definecolor{cvprblue}{rgb}{0.21,0.49,0.74}
\usepackage[pagebackref,breaklinks,colorlinks,allcolors=cvprblue]{hyperref}

\def\confName{CVPR}
\def\confYear{2027}

\title{YOYO: Training-Free Revisable Visual Token Compression for Video LLMs}

\author{Rui Yang$^{1}$ \quad Yiran Qiao$^{1}$ \quad Linlin Hou$^{1}$ \quad Wuche Liu$^{1}$ \quad Jing Ma$^{1,\dagger}$\\
$^{1}$Case Western Reserve University\\
{\small $^{\dagger}$Corresponding author}
}

\begin{document}

\twocolumn[{%
\renewcommand\twocolumn[1][]{#1}%
\maketitle
\begin{center}
    \centering
    \captionsetup{type=figure}
    \vspace{-12pt}
    \includegraphics[width=\textwidth]{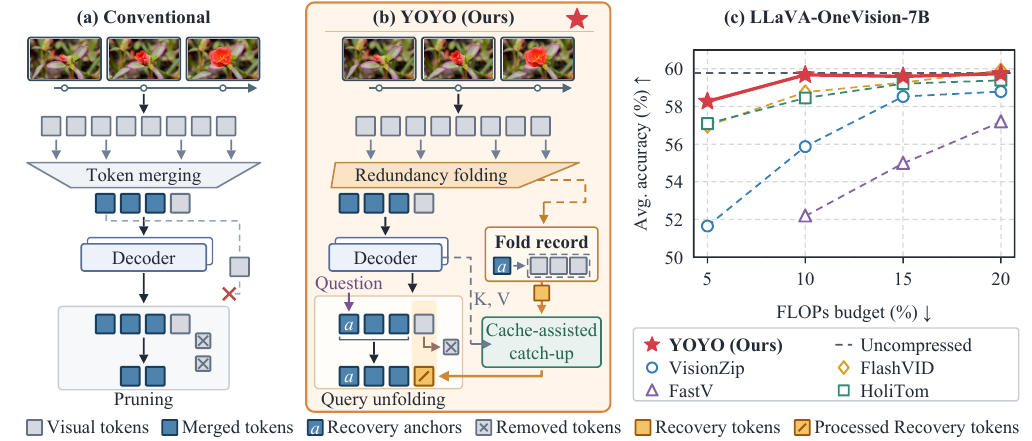}
    \captionof{figure}{
    Overview of \ours{} and comparison with conventional visual token
compression methods.
(a) Methods merge or prune visual tokens without
subsequent recovery.
(b) \ours{} combines redundancy folding, query unfolding, and
cache-assisted catch-up to selectively recover question-relevant
visual tokens.
(c) At matched FLOPs budgets on LLaVA-OneVision-7B, \ours{} achieves
its largest margin over competing methods at 5\% and stays within
0.2 percentage points of the uncompressed model at the evaluated
budgets of 10--20\%.
    }
    \label{fig:teaser}
\end{center}%
}]

\begin{abstract}
Video large language models (Video LLMs) process
hundreds of visual tokens per frame, making long-video
inference expensive even with sparse frame sampling.
Visual token compression reduces this cost but may
obscure fine-grained evidence needed for question
answering, and most existing methods rarely revisit
the original features once tokens are merged or pruned.
We propose \textbf{\ours{}}, a training-free
fold-then-unfold framework that makes early
compression decisions revisable.
Redundanc\textbf{Y}-aware f\textbf{O}lding compresses
visual tokens across frames while preserving their
correspondence to the original features.
At an intermediate decoder layer, quer\textbf{Y}-guided
unf\textbf{O}lding uses question-conditioned attention to
selectively recover these features.
Recovered tokens replace less-attended visual tokens
without increasing the active visual-token count.
Cache-assisted catch-up processes only the recovered
tokens through the skipped decoder layers using
cached keys and values, avoiding recomputation
of the existing sequence.
Across four video understanding benchmarks,
\ours{} outperforms strong training-free baselines
at matched FLOPs on both LLaVA-OneVision and
Qwen2.5-VL, achieving the highest average accuracy
at every evaluated budget on Qwen2.5-VL.
On LLaVA-OneVision, it retains 97.5\% of the
uncompressed average accuracy at a 5\% visual-token
prefilling FLOPs budget that includes catch-up,
and on LongVideoBench it surpasses the uncompressed
model using only 9.4\% of the visual-token
prefilling FLOPs, with a $2.33\times$ speedup
in time to first token.
\end{abstract}

\section{Introduction}
\label{sec:intro}

Video large language models (Video LLMs) typically process long videos by sampling a limited number of frames.
Yet each sampled frame can contribute hundreds of visual tokens, making inference computationally expensive even at low sampling rates.
Visual token compression reduces this cost, but aggressive compression risks discarding the evidence needed to answer a question.

Existing methods compress visual tokens at different stages of the inference pipeline.
Some methods reduce tokens before they enter the LLM, using visual saliency or spatiotemporal redundancy \cite{yang2026visionziplongerbetternecessary, shen2025fastviddynamicdensitypruning, shen2024longvuspatiotemporaladaptivecompression, li2025videochatflashhierarchicalcompressionlongcontext, bagrov2025efficientvideosamplingpruning}.
Others prune tokens within the LLM using question-aware attention or decoder-stage signals
\cite{chen2024imageworth12tokens,
xing2025pyramiddropacceleratinglargevisionlanguage,
zhang2025sparsevlmvisualtokensparsification, zhang2025textvisualattentionexploitingvisual, fan2025mathcalvisimathcalprunerdecodingdiscontinuouscrossmodal},
while hybrid approaches combine early compression with subsequent token reduction
\cite{shao2025holitomholistictokenmerging,
tao2025dycokedynamiccompressiontokens,
fu2025framefusioncombiningsimilarityimportance}.
Despite these differences, most approaches treat early compression as a largely irreversible process:
later decoder layers can assess the surviving tokens, but cannot directly restore the original features lost through earlier merging or pruning
(Fig.~\ref{fig:teaser}(a)).

This limitation matters because early compression decisions are often based on visual similarity, which does not necessarily imply redundancy for a given question.
Two nearly identical frames may differ in a brief action or a subtle change in an object's state, and that difference may determine the correct answer.
Merging visual tokens before they enter the LLM can obscure such details, since question-conditioned signals emerge only later within the decoder.
Although later layers can better identify question-relevant visual evidence, they can only operate on the representations that remain.
This raises a natural question: \textit{can early compression decisions be revisited as the decoder develops a clearer view of which visual details matter?}
Doing so requires preserving access to the original features and selectively recovering them when needed.

However, turning this idea into an efficient method raises two challenges.
First, recovery must be selective.
Question-relevant details make up only a small part of the original features, and under a fixed visual-token budget, every restored feature takes the place of an existing token.
A feature should therefore be restored only when it is more relevant to the question than the token it replaces.
Second, recovered features must be integrated at an intermediate layer without reprocessing the sequence.
The active tokens have passed through the preceding layers, whereas the recovered features have not, so directly inserting them would mix representations from different decoder depths.
Reprocessing the entire sequence would resolve this mismatch, but would repeat much of the computation saved by early compression.

We introduce \textbf{\ours{}}, a training-free fold-then-unfold framework that makes early visual token compression revisable (Fig.~\ref{fig:teaser}(b)).
\ours{} first applies redundanc\textbf{Y}-aware f\textbf{O}lding across frames, followed by token merging, to form a compact visual sequence before LLM processing.
A fold record preserves the correspondence between compressed tokens and their original features.
To address the first challenge, quer\textbf{Y}-guided unf\textbf{O}lding uses question-conditioned attention at an intermediate decoder layer to identify compressed tokens as recovery anchors.
Selected original features associated with these anchors then replace less-attended visual tokens, keeping the active visual-token count unchanged.
An on-demand stopping rule accepts a replacement only when the recovered feature is expected to receive more attention than the token it replaces.
To address the second challenge, cache-assisted catch-up processes only the recovered tokens through the skipped layers, reusing cached keys and values without recomputing the existing sequence.
Intuitively, each decoder layer expects inputs that have accumulated context from preceding layers.
Catch-up provides this context by letting the recovered tokens attend to the cached keys and values at each skipped layer.
The recovered tokens thus reach the current layer at the same decoder depth as the surviving tokens, allowing subsequent layers to use their recovered details directly.
By processing only the recovered tokens, catch-up requires a small fraction of the cost of full recomputation while matching its accuracy (Sec.~\ref{sec:exp_analysis}).
Together, these steps allow the model to reduce redundancy early while selectively recovering question-relevant details at later layers.

Our contributions are summarized as follows:
\begin{itemize}
    \item We demonstrate that early visual token compression can be refined using question-conditioned signals from intermediate decoder layers, allowing the model to recover original visual evidence
    that would otherwise be obscured by merging.

    \item We propose \ours{}, a training-free fold-then-unfold framework that combines redundancy-aware folding, query-guided unfolding,
    and cache-assisted catch-up to recover question-relevant details at an intermediate
    decoder layer, without increasing the active
    visual-token count or recomputing the existing
    sequence.

    \item Across four video understanding benchmarks,
    \ours{} outperforms strong training-free baselines
    at matched FLOPs on both LLaVA-OneVision and Qwen2.5-VL.
    It achieves the highest average accuracy at every evaluated budget on Qwen2.5-VL and retains
    97.5\% of the uncompressed accuracy at a 5\% budget on LLaVA-OneVision
    (Fig.~\ref{fig:teaser}(c)).
    On LongVideoBench, it surpasses the uncompressed model using only 9.4\% of the visual-token prefilling FLOPs, with a $2.33\times$ speedup in time to first token.
\end{itemize}

\section{Related Work}
\label{sec:related}

\paragraph{Early visual token compression.}
Early compression reduces the visual sequence before it enters the LLM. 
Token merging and diversity-aware reduction have also been explored~\cite{bolya2023tokenmergingvitfaster,wen2025stoplookingimportanttokens,alvar2025divprunediversitybasedvisualtoken,choi2025representationshiftunifyingtoken}.
LLaVA-PruMerge selects salient visual tokens and merges redundant features, while VisionZip combines
attention-based selection with similarity-based merging
\cite{shang2026llavaprumergeadaptivetokenreduction,
yang2026visionziplongerbetternecessary}. Other methods explore saliency, diversity, compressibility, or token sensitivity
~\cite{pei2025greedypruneretentingcriticalvisual,zeng2025glimpsecompressdynamicvisual,lu2026lrcplowrankcompressibilityguided,kim2026zooprunetrainingfreetokenpruning}.
For videos, spatiotemporal redundancy is reduced through token merging, semantic grouping, and density-based pruning
~\cite{shen2025fastviddynamicdensitypruning, hyun2025multigranularspatiotemporaltokenmerging,sun2025llavascissortokencompressionsemantic,ju2026forestprunehighratiovisualtoken,zhang2026gstepglobalspatiotemporaldensitydriven}.
Video compression can further adapt to content or codec information
~\cite{regmi2026contentawareadaptivetokenpruning,sheng2026videocodecguidedtrainingfreetoken}.
These methods primarily rely on visual features available before LLM processing, without using
question-conditioned signals from intermediate decoder layers.

\paragraph{Decoder-guided and hybrid token compression.}
FastV and PyramidDrop use decoder attention to prune less-attended visual tokens
\cite{chen2024imageworth12tokens,
xing2025pyramiddropacceleratinglargevisionlanguage}.
SparseVLM uses text-guided attention for progressive token pruning and recycles information
from pruned tokens
\cite{zhang2025sparsevlmvisualtokensparsification}. 
Related work also studies attention-guided pruning
schedules, debiasing, and position handling
~\cite{ye2024fitprunefasttrainingfree,sun2025adatpattentiondebiasedtokenpruning,wang2026layerawarepositionembeddingsvisual}.
AIM, PruneVid, and HoliTom combine early redundancy reduction with token compression inside the LLM
\cite{zhong2025aimadaptiveinferencemultimodal,
huang2024prunevidvisualtokenpruning,
shao2025holitomholistictokenmerging}. 
Other hybrid methods combine text-guided reduction
with merging or temporal allocation
~\cite{cao2023pumerpruningmergingtokens,li2026todreeffectivevisualtoken,li2026teqcotemporalquotaconsistency}.
FrameFusion performs similarity-based merging in early layers followed by importance-based pruning in deeper layers
\cite{fu2025framefusioncombiningsimilarityimportance}.
DyToK further uses LLM-guided keyframe priors to adapt token budgets across frames
\cite{li2025morewheredynamictoken}.
Although these methods reduce redundancy at different stages, they do not directly restore
the original features of previously merged tokens at later decoder layers.

\paragraph{Visual information preservation and recovery.}
Several methods aim to preserve or recover visual information lost during token reduction.
Recoverable Compression uses text--visual similarity to recover selected tokens before LLM processing
\cite{chen2024recoverablecompressionmultimodalvision}.
VFlowOpt aggregates pruned features into recycled tokens
\cite{yang2025vflowopttokenpruningframework},
while DyMU uses virtual unmerging to approximate the attention behavior of an uncompressed sequence
\cite{wang2025dymudynamicmergingvirtual}.
For video understanding, DToMA uses prediction uncertainty to trigger visual information injection into intermediate feed-forward layers
\cite{ijcai2025p258}. 
Complementary work studies computation bypass or post-training recovery ~\cite{chowdhury2026patchingpruningvisualcomputation,yin2026rescuingpruningrethinkingvisual}.
In contrast, \ours{} uses question-conditioned attention to restore the original features associated with folded tokens directly into
the active visual sequence at an intermediate decoder layer.
The recovered features replace less-attended tokens without increasing the active visual-token count.
Cache-assisted catch-up then brings the recovered tokens to the current decoder depth by reusing cached keys and values, without recomputing the existing sequence.

\section{Method}
\label{sec:method}

\begin{figure*}[t]
    \centering
    \includegraphics[width=\textwidth]{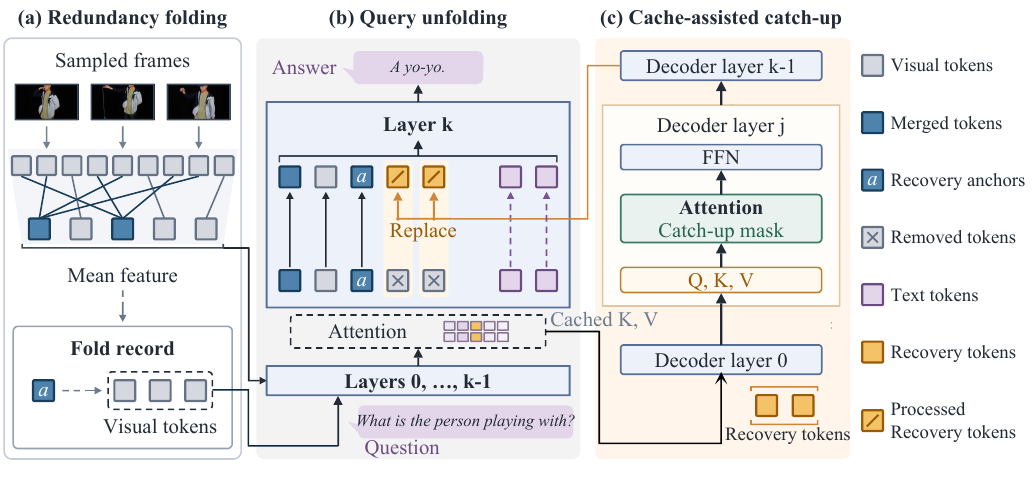}
    \vspace{-2em}
    \caption{
    Overview of \ours{}. (a) \textbf{Redundancy folding}: At each spatial position, temporally similar visual tokens (cosine similarity $>$ $\tau$) are folded into their mean feature, followed by local merging if needed. A fold record tracks the original tokens represented by each merged token. (b) \textbf{Query unfolding}: Before layer $k$, question-to-visual attention identifies high-attention tokens as recovery anchors. Their folded members are recovered by replacing low-attention tokens when their estimated attention (anchor attention divided by group size) is higher, keeping the token count unchanged. (c) \textbf{Cache-assisted catch-up}: Recovered tokens are processed from their original features through layers $0,\ldots,k-1$ using cached keys and values. The catch-up mask allows attention to the prompt, cached visual tokens up to each anchor, and recovered tokens with the same or earlier anchors, but not the question. The cache remains unchanged.
    }
    \label{fig:overview}
\end{figure*}

\ours{} makes early visual token compression \emph{revisable}.
As illustrated in Fig.~\ref{fig:overview}, redundancy-aware folding compresses visual tokens before LLM processing while preserving access to their original features through a fold record.
Attention-guided progressive pruning further reduces the active token count under a non-increasing layer-wise width schedule.
At an intermediate decoder layer, query-guided unfolding uses question-conditioned attention to restore selected features in place of an equal number of less-attended visual tokens.
Cache-assisted catch-up then processes the recovered features through the skipped layers using cached keys and values, without recomputing the existing sequence.
The entire procedure is training-free: it adds no learnable parameters and operates directly on a frozen Video LLM.

\subsection{Preliminaries}
\label{sec:prelim}

Given $B$ sampled video frames, let $\mathbf{x}_{t,p}\in\mathbb{R}^{D}$ denote the projected visual token at spatial position $p$ in frame $t$.
The visual tokens and text are processed by an $L$-layer causal language model.
As in attention-based visual-token pruning~\cite{xing2025pyramiddropacceleratinglargevisionlanguage,zhong2025aimadaptiveinferencemultimodal}, we score visual tokens using attention from the text following the video:
\begin{equation}
    s_i=\max_h\sum_{q=1}^{N_q}A_h^{(\ell)}(q,i),
    \label{eq:score}
\end{equation}
where $N_q$ is the number of trailing text tokens and $A_h^{(\ell)}(q,i)$ is the attention from text token $q$ to visual token $i$ in head $h$ at layer $\ell$.
These scores guide progressive pruning under a non-increasing layer-wise width schedule, with the aggregation-weight adjustment defined in Sec.~\ref{sec:fold}, and select the recovery anchors for query-guided unfolding (Sec.~\ref{sec:unfold}).

\subsection{Redundancy-Aware Folding}
\label{sec:fold}

\paragraph{Cross-frame folding.}
Video frames often contain similar visual content, even when they are not adjacent.
For each spatial position $p$, we process frames in temporal order and assign each token to the earliest existing group whose reference token has cosine similarity greater than $\tau$; otherwise, we create a new group.
The reference is the first token in the group, rather than its most recent member.
This allows non-adjacent observations to share a group without chaining consecutive matches.
Each group is represented by its mean feature:
\begin{equation}
    \mathbf{z}_{p,g}
    =\frac{1}{|\mathcal{G}_{p,g}|}
    \sum_{t\in\mathcal{G}_{p,g}}\mathbf{x}_{t,p},
    \label{eq:fold}
\end{equation}
where $\mathcal{G}_{p,g}$ contains the frame indices assigned to group $g$ at spatial position $p$.

If folding leaves more than $N_{\max}$ tokens, we further compress tokens within local spatiotemporal windows.
Each window receives a retention quota proportional to its number of tokens.
Vision-attention-guided farthest-point sampling selects diverse representatives, and the remaining tokens are merged into their most similar representatives using weighted averaging.

\paragraph{Fold record.}
For each surviving token, we retain a mapping to the original features available for recovery.
The record includes original members of surviving multi-frame groups and original features associated with tokens removed by subsequent merging.
These features remain outside the active decoder sequence until selected for recovery.

We separately maintain an effective aggregation weight $m_i$, initialized to the number of original tokens in each cross-frame group and updated by accumulating the weights used in subsequent feature merges.
Progressive pruning uses the mass-adjusted score $\tilde{s}_i=s_i\max(1,m_i)^\beta$, where $\beta$ controls the contribution of aggregation weight.
Note that $m_i$ is an accumulated merge weight, distinct from the number of recoverable members used in Eq.~\ref{eq:share}.

\subsection{Query-Guided Unfolding}
\label{sec:unfold}

Folding is driven by visual redundancy before the question can inform which details matter; unfolding revisits these decisions once question-conditioned attention is available.
At the input of decoder layer $k$, we compute text-to-visual attention using that layer's normalization and query/key projections, before its regular forward pass.
We obtain $s_i$ from Eq.~\ref{eq:score} without mass adjustment and select the top-attended 20\% of surviving visual tokens as \emph{recovery anchors}.

Let $\mathcal R_a$ denote the full set of recoverable original features associated with anchor $a$ in the fold record.
We first rank candidates by their anchors' attention ranks, using vision-side attention to break ties.
We propose up to $M_{\max}$ candidates, limited by the number of available recoverable features and non-anchor survivors.

\paragraph{On-demand recovery.}
For each proposed candidate $c\in\mathcal R_a$, we use the attention-sharing score
\begin{equation}
    r_c=\frac{s_a}{1+|\mathcal R_a|},
    \label{eq:share}
\end{equation}
where the denominator counts the full recorded member set plus the retained anchor.
It does not depend on how many members are proposed for recovery.

We sort the proposed candidates by decreasing $r_c$ and pair them with non-anchor survivors in increasing order of $s_i$.
A pair $(c,v)$ is accepted if $r_c>\lambda s_v$, with $\lambda=1$ in the main method.
Recovery stops at the first failed comparison or when the proposed candidates are exhausted.
This stopping rule determines the number $M$ of recovered tokens; an equal number of low-attention survivors is removed, keeping the active visual-token count unchanged.

\subsection{Cache-Assisted Catch-Up}
\label{sec:catchup}

A recovered feature has not passed through layers $0,\ldots,k-1$.
Inserting it directly at layer $k$ would mix representations from different decoder depths.
We therefore process only the recovered tokens through these skipped layers, reusing the cached keys and values of previously processed tokens:
\begin{equation}
    \begin{aligned}
    \mathbf{H}^{(\ell+1)}_{\mathcal U}
    &=f^{(\ell)}\!\left(
    \mathbf{H}^{(\ell)}_{\mathcal U};
    \mathbf{K}^{(\ell)}_{\mathrm{cache}},
    \mathbf{V}^{(\ell)}_{\mathrm{cache}}
    \right),\\
    &\qquad 0\leq\ell<k,
    \end{aligned}
    \label{eq:catchup}
\end{equation}
where $\mathcal U$ is the recovered set and $\mathbf{H}^{(0)}_{\mathcal U}$ contains its original projected features.
The function $f^{(\ell)}$ applies the decoder layer to the recovered states, computing their queries, keys, and values.
Under the causal attention mask, each recovered token attends to the cached and recovered tokens available to it.
The cached keys and values remain unchanged.
After catch-up, the recovered tokens replace the selected survivors at layer $k$, keeping the active visual-token count unchanged.
Processing then continues from decoder layer $k$.

\paragraph{Compute accounting.}
At a skipped layer with $N_c$ cached tokens, catch-up processes only
the $M$ recovered tokens, requiring roughly $M/(N_c+M)$ of the
compute needed to recompute that layer over all $N_c+M$ tokens.
We define compute budgets using the visual-token prefilling FLOPs
ratio, including this catch-up cost:
\begin{equation}
    R_{\mathrm{FLOPs}}
    = \frac{C_{\mathrm{main}} + C_{\mathrm{cu}}}
    {C_{\mathrm{full}}},
    \label{eq:cost}
\end{equation}
where $C_{\mathrm{main}}$ is the visual-token prefilling cost under
the executed width schedule, $C_{\mathrm{cu}}$ is the additional
catch-up cost, and $C_{\mathrm{full}}$ is the corresponding cost
of the uncompressed reference under the same cost model.
For comparisons at matched total inference FLOPs, we additionally
account for visual encoding, compression, selection, and decoding
(Appendix~\ref{app:exp_details}).

\section{Experiments}
\label{sec:exp}

Our experiments address three questions.
(1) Does \ours{} improve accuracy over strong training-free baselines at matched inference FLOPs (Sec.~\ref{sec:exp_main})?
(2) Does recovery preserve the efficiency benefits of early compression (Sec.~\ref{sec:exp_efficiency})?
(3) How do redundancy-aware folding, query-guided unfolding, and cache-assisted catch-up each contribute to these gains (Sec.~\ref{sec:exp_analysis})?

\renewcommand{\dbltopfraction}{0.7}

\begin{table*}[t]
\centering
\caption{Accuracy on LLaVA-OneVision-7B at matched inference FLOPs.
Avg. is the mean of the five scores; Rel. is the percentage of the uncompressed average retained.
Best and second-best results are bold and underlined.
$^{\dagger}$FastV cannot reach the 5\% FLOPs budget because its initial layers process all visual tokens. All averages relative accuracies are computed from unrounded values. }
\label{tab:ov}
\small
\setlength{\tabcolsep}{9pt}
\renewcommand{\arraystretch}{1.1}
\setlength{\heavyrulewidth}{1pt}
\setlength{\lightrulewidth}{0.6pt}
\setlength{\arrayrulewidth}{0.6pt}
\newcommand{\budgetrow}[1]{%
  \specialrule{\lightrulewidth}{\aboverulesep}{2pt}%
  \noalign{\global\setbox\csname @arstrutbox\endcsname\hbox{\vrule height 1.6ex depth 0.45ex width 0pt}}%
  \rowcolor{gray!12}\multicolumn{8}{c}{\textit{#1}} \\
  \noalign{\global\setbox\csname @arstrutbox\endcsname\hbox{\vrule height \arraystretch\ht\strutbox depth \arraystretch\dp\strutbox width 0pt}}%
  \noalign{\vskip 2pt}}
\begin{tabular}{l|ccccc|cc}
\toprule
\textbf{Method} & \textbf{LVB} & \textbf{VideoMME} & \textbf{MLVU} & \textbf{TB-S} & \textbf{TB-L} & \textbf{Avg.} & \textbf{Rel. (\%)} \\
\midrule
Uncompressed (100\%) & 56.32 & 58.63 & 63.08 & 61.96 & 58.91 & 59.78 & 100.0 \\
\budgetrow{FLOPs = 5\%}
FastV$^{\dagger}$  & --                 & --                 & --                 & --                 & --                 & --                 & --                 \\
VisionZip          & 45.85              & 49.89              & 55.03              & 53.25              & 54.24              & 51.65              & 86.4               \\
FlashVID           & 53.85              & 55.11              & \underline{60.41}  & \underline{58.45}  & \textbf{57.03}     & 56.97              & 95.3               \\
HoliTom            & \underline{54.97}  & \underline{55.74}  & 60.03              & 58.25              & 56.43              & \underline{57.09}  & \underline{95.5}   \\
\textbf{\ours{}}   & \textbf{55.87}     & \textbf{57.04}     & \textbf{61.58}     & \textbf{59.92}     & \underline{56.94}  & \textbf{58.27}     & \textbf{97.5}      \\
\budgetrow{FLOPs = 10\%}
FastV              & 46.97              & 48.89              & 52.32              & 56.46              & 56.28              & 52.18              & 87.3               \\
VisionZip          & 50.86              & 53.93              & 59.54              & 57.98              & 57.05              & 55.87              & 93.5               \\
FlashVID           & 56.17              & \underline{57.63}  & \underline{62.15}  & \underline{60.27}  & \underline{57.59}  & \underline{58.76}  & \underline{98.3}   \\
HoliTom            & \underline{56.84}  & 56.56              & 61.47              & 59.92              & 57.47              & 58.45              & 97.8               \\
\textbf{\ours{}}   & \textbf{57.74}     & \textbf{58.93}     & \textbf{62.78}     & \textbf{61.14}     & \textbf{57.83}     & \textbf{59.68}     & \textbf{99.8}      \\
\budgetrow{FLOPs = 15\%}
FastV              & 50.79              & 51.78              & 56.42              & 58.21              & 57.68              & 54.98              & 92.0               \\
VisionZip          & 55.50              & 57.33              & 61.94              & 59.43              & 58.43              & 58.53              & 97.9               \\
FlashVID           & 55.87              & 58.15              & \underline{63.09}  & \underline{60.88}  & 58.36              & \underline{59.27}  & \underline{99.1}   \\
HoliTom            & \underline{56.10}  & \textbf{58.67}     & 62.52              & 60.22              & \underline{58.56}  & 59.21              & 99.0               \\
\textbf{\ours{}}   & \textbf{56.17}     & \underline{58.41}  & \textbf{63.13}     & \textbf{61.46}     & \textbf{58.81}     & \textbf{59.60}     & \textbf{99.7}      \\
\budgetrow{FLOPs = 20\%}
FastV              & 55.05              & 55.04              & 58.05              & 58.94              & \textbf{58.83}     & 57.18              & 95.7               \\
VisionZip          & 54.97              & 58.22              & 62.21              & 60.04              & 58.51              & 58.79              & 98.3               \\
FlashVID           & \textbf{57.97}     & \textbf{59.26}     & \underline{62.82}  & \underline{60.73}  & \underline{58.81}  & \textbf{59.92}     & \textbf{100.2}     \\
HoliTom            & \underline{56.25}  & 58.81              & 62.76              & 60.39              & 58.74              & 59.39              & 99.3               \\
\textbf{\ours{}}   & 56.02              & \underline{59.04}  & \textbf{63.58}     & \textbf{61.25}     & \textbf{58.83}     & \underline{59.74}  & \underline{99.9}   \\
\bottomrule
\end{tabular}
\end{table*}

\begin{table*}[t]
\centering
\caption{Accuracy on Qwen2.5-VL-7B.
Avg. is the mean of the five scores; Rel. is the percentage of the uncompressed average retained.
Best and second-best results are bold and underlined.
$^{\dagger}$FastV cannot reach the 5\% FLOPs budget.}
\label{tab:qwen}
\small
\setlength{\tabcolsep}{9pt}
\renewcommand{\arraystretch}{1.1}
\setlength{\heavyrulewidth}{1pt}
\setlength{\lightrulewidth}{0.6pt}
\setlength{\arrayrulewidth}{0.6pt}
\newcommand{\budgetrow}[1]{%
  \specialrule{\lightrulewidth}{\aboverulesep}{2pt}%
  \noalign{\global\setbox\csname @arstrutbox\endcsname\hbox{\vrule height 1.6ex depth 0.45ex width 0pt}}%
  \rowcolor{gray!12}\multicolumn{8}{c}{\textit{#1}} \\
  \noalign{\global\setbox\csname @arstrutbox\endcsname\hbox{\vrule height \arraystretch\ht\strutbox depth \arraystretch\dp\strutbox width 0pt}}%
  \noalign{\vskip 2pt}}
\begin{tabular}{l|ccccc|cc}
\toprule
\textbf{Method} & \textbf{LVB} & \textbf{VideoMME} & \textbf{MLVU} & \textbf{TB-S} & \textbf{TB-L} & \textbf{Avg.} & \textbf{Rel. (\%)} \\
\midrule
Uncompressed (100\%) & 57.97 & 60.48 & 59.17 & 70.65 & 62.35 & 62.12 & 100.0 \\
\budgetrow{FLOPs = 5\%}
FastV$^{\dagger}$  & --                 & --                 & --                 & --                 & --                 & --                 & --                 \\
VisionZip          & \textbf{52.13}     & 51.48              & 52.43              & 65.33              & 59.89              & 56.25              & 90.5               \\
FlashVID           & \underline{50.93}  & \textbf{52.93}     & \textbf{54.39}     & \underline{65.51}  & 59.65              & \underline{56.68}  & \underline{91.2}   \\
HoliTom            & 50.11              & 52.22              & 53.56              & 65.19              & \textbf{60.51}     & 56.32              & 90.7               \\
\textbf{\ours{}}   & 50.56              & \underline{52.67}  & \underline{54.00}  & \textbf{66.47}     & \underline{60.09}  & \textbf{56.76}     & \textbf{91.4}      \\
\budgetrow{FLOPs = 10\%}
FastV              & 43.53              & 44.89              & 41.69              & 60.91              & 57.54              & 49.71              & 80.0               \\
VisionZip          & \underline{53.33}  & 53.41              & 55.46              & 66.66              & 60.75              & 57.92              & 93.2               \\
FlashVID           & \underline{53.33}  & 54.63              & \textbf{56.69}     & 67.21              & 60.98              & \underline{58.57}  & \underline{94.3}   \\
HoliTom            & 52.21              & \underline{55.26}  & 55.43              & \underline{67.45}  & \textbf{61.42}     & 58.35              & 93.9               \\
\textbf{\ours{}}   & \textbf{54.23}     & \textbf{56.33}     & \underline{56.50}  & \textbf{67.65}     & \underline{61.19}  & \textbf{59.18}     & \textbf{95.3}      \\
\budgetrow{FLOPs = 15\%}
FastV              & 45.62              & 51.15              & 48.62              & 64.87              & 59.00              & 53.85              & 86.7               \\
VisionZip          & \underline{54.97}  & 53.78              & 56.47              & 67.75              & 61.46              & 58.89              & 94.8               \\
FlashVID           & 54.38              & \underline{56.41}  & \underline{57.31}  & 68.19              & 60.98              & 59.45              & 95.7               \\
HoliTom            & 54.15              & 56.15              & 56.69              & \underline{68.61}  & \textbf{62.17}     & \underline{59.56}  & \underline{95.9}   \\
\textbf{\ours{}}   & \textbf{55.50}     & \textbf{57.81}     & \textbf{57.61}     & \textbf{68.75}     & \underline{61.80}  & \textbf{60.30}     & \textbf{97.1}      \\
\budgetrow{FLOPs = 20\%}
FastV              & 47.27              & 53.93              & 51.92              & 67.82              & 60.60              & 56.31              & 90.6               \\
VisionZip          & 55.87              & 55.19              & 56.41              & 68.33              & 61.35              & 59.43              & 95.7               \\
FlashVID           & \underline{56.32}  & \underline{57.11}  & 57.75              & 68.84              & 61.59              & \underline{60.32}  & \underline{97.1}   \\
HoliTom            & 54.97              & 56.78              & \underline{58.02}  & \underline{69.10}  & \underline{61.99}  & 60.17              & 96.9               \\
\textbf{\ours{}}   & \textbf{56.62}     & \textbf{58.78}     & \textbf{58.63}     & \textbf{69.34}     & \textbf{62.01}     & \textbf{61.07}     & \textbf{98.3}      \\
\bottomrule
\end{tabular}
\end{table*}

\subsection{Experimental Setup}
\label{sec:exp_setup}

\paragraph{Benchmarks.}
We evaluate on LongVideoBench (LVB)~\cite{wu2024longvideobenchbenchmarklongcontextinterleaved}, VideoMME~\cite{fu2025videommefirstevercomprehensiveevaluation}, MLVU~\cite{zhou2025mlvubenchmarkingmultitasklong}, and TemporalBench~\cite{cai2024temporalbenchbenchmarkingfinegrainedtemporal}.
We report TemporalBench's short (TB-S) and long (TB-L) subsets separately.
We use accuracy for each benchmark and macro-averaged accuracy for MLVU.

\paragraph{Models and baselines.}
We evaluate LLaVA-OneVision-7B~\cite{li2024llavaonevisioneasyvisualtask} and Qwen2.5-VL-7B~\cite{bai2025qwen25vltechnicalreport} with 32 sampled frames, using \texttt{lmms-eval}~\cite{Zhang_2025}.
We compare \ours{} with FastV~\cite{chen2024imageworth12tokens}, VisionZip~\cite{yang2026visionziplongerbetternecessary}, FlashVID~\cite{fan2026flashvidefficientvideolarge}, and HoliTom~\cite{shao2025holitomholistictokenmerging} under the same evaluation pipeline and input settings for each backbone.

\paragraph{Compute budgets.}
We evaluate \ours{} at visual-token prefilling FLOPs budgets of 5\%, 10\%, 15\%, and 20\% of the uncompressed reference, including catch-up.
At each budget, baselines are configured to match \ours{} in total inference FLOPs.
Implementation details, FLOPs accounting, and statistical analyses are provided in Appendix~\ref{app:exp_details}.

\subsection{Main Results}
\label{sec:exp_main}

\paragraph{LLaVA-OneVision.}
Table~\ref{tab:ov} shows that \ours{} achieves the highest average accuracy at the 5\%, 10\%, and 15\% budgets.
At 5\%, the most aggressive budget, it outperforms the strongest baseline, HoliTom, by 1.18 points and retains 97.5\% of the uncompressed model's average accuracy (Fig.~\ref{fig:teaser}(c)).
At 10\%, it ranks first on all five evaluation sets and retains 99.8\%, within 0.10 points of the uncompressed model.
Its 10\%-budget average also exceeds every baseline at the 15\% budget, achieving higher accuracy at a lower compute budget.

\begin{figure}[htb]
    \centering
    \includegraphics[width=\linewidth]{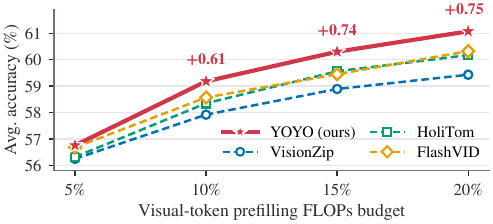}
    \caption{Accuracy--efficiency trade-off on Qwen2.5-VL-7B.
    Mean of five evaluation scores at each visual-token prefilling FLOPs budget; labels give the gain of \ours{} over the strongest baseline at that budget.}
    \label{fig:qwen_tradeoff}
\end{figure}

\paragraph{Qwen2.5-VL.}
Table~\ref{tab:qwen} shows that \ours{} achieves the highest average accuracy at all four budgets on Qwen2.5-VL.
At the 10\%, 15\%, and 20\% budgets, it outperforms the strongest baseline by 0.61, 0.74, and 0.75 points, respectively, and at 20\% it ranks first on all five evaluation sets.
With a 15\% budget, \ours{} is already on par with the strongest baseline at 20\%.
The accuracy--compute trends are summarized in Fig.~\ref{fig:qwen_tradeoff}.

\paragraph{Statistical significance.}
Pooled over budgets and evaluation sets, \ours{} outperforms baselines on both backbones, with gains of 0.57 to 6.89 points (Table~\ref{tab:main_paired}; Appendix~\ref{app:statistics}): all 95\% confidence intervals exclude zero, and all Holm-adjusted $p$-values are at most 0.003.

\subsection{Inference Efficiency}
\label{sec:exp_efficiency}

Table~\ref{tab:efficiency} compares latency and memory at the 10\% budget.
Relative to uncompressed inference, \ours{} achieves $2.33\times$ TTFT speedup and $1.50\times$ end-to-end generation speedup, while reducing the visual KV cache by $9.3\times$.
Even with unfolding and catch-up included, it has the lowest TTFT, decoding latency, end-to-end latency, and peak GPU memory among all compared methods, using 11\% less peak memory than uncompressed inference (16.49 vs.\ 18.54~GB).
Together with the highest average accuracy at this budget (Table~\ref{tab:ov}), these results show that recovering visual details preserves the practical benefits of early compression.

\begin{table}[htb]
\centering
\caption{Inference efficiency of LLaVA-OneVision-7B on LongVideoBench at the 10\% budget (RTX A6000; Appendix~\ref{app:timing_protocol}).
KV: visual KV cache summed over decoder layers; Mem.: peak GPU memory; TTFT: time to first token; TPOT: time per output token; E2E: latency for 128 generated tokens.
Lower is better in every column.}
\label{tab:efficiency}
\small
\renewcommand{\arraystretch}{1.1}
\begin{tabular*}{\columnwidth}{@{\extracolsep{\fill}}lrrrrr@{}}
\toprule
       & KV   & Mem. & TTFT & TPOT     & E2E  \\
Method & (MB) & (GB) & (ms) & (ms/tok) & (ms) \\
\midrule
Uncompressed & 343.1 & 18.54 & 1693.5 & 34.83 & 6115 \\
FastV        & \textbf{34.3} & 18.54 & 728.0 & 26.72 & 4071 \\
VisionZip    & 38.6 & 17.90 & 728.8 & 26.47 & 4087 \\
FlashVID     & 38.5 & 18.54 & 736.8 & 26.44 & 4095 \\
HoliTom      & 39.0 & 17.85 & 764.9 & 26.90 & 4182 \\
\ours{}      & 37.0 & \textbf{16.49} & \textbf{726.0} & \textbf{26.27} & \textbf{4064} \\
\bottomrule
\end{tabular*}
\end{table}

\subsection{Ablation Study}
\label{sec:exp_analysis}

We study the main components on LLaVA-OneVision-7B at the 10\% budget.
Table~\ref{tab:components} reports results with one component removed at a time.
The full method achieves the highest average accuracy among these variants while using the fewest FLOPs.
Additional controls and statistical results are provided in Appendix~\ref{app:recovery_results}.

\begin{table}[htb]
\centering
\caption{Component ablations on LLaVA-OneVision-7B at the 10\% budget.
Each row removes one component.
The stopping rule accepts a recovered feature only while its estimated attention exceeds that of the token it replaces; without it, all proposed replacements are accepted.
FLOPs are relative to uncompressed visual-token prefilling.}
\label{tab:components}
\small
\renewcommand{\arraystretch}{1.1}
\begin{tabular*}{\columnwidth}{@{\extracolsep{\fill}}lrr@{}}
\toprule
Variant & Avg. & FLOPs (\%) \\
\midrule
\ours{}                      & \textbf{59.68} & \textbf{9.37} \\
w/o redundancy-aware folding & 59.50 & 9.67 \\
w/o query-guided unfolding   & 59.25 & 9.54 \\
w/o stopping rule            & 59.37 & 9.55 \\
\bottomrule
\end{tabular*}
\end{table}

\paragraph{Redundancy-aware folding.}
Table~\ref{tab:folding} compares folding restricted to consecutive frames with folding that also allows non-adjacent frames.
Allowing non-adjacent frames to share a group retains fewer tokens and improves fidelity on all three benchmarks.
On LVB, it retains 57.5\% of the original tokens, compared with 67.0\% for adjacent-frame folding.
This allows recurring content to be merged even when separated by intervening frames.
At the same final token count, fidelity on LVB increases from 0.766 without folding to 0.850.

\begin{table}[htb]
\centering
\caption{Redundancy-aware folding on LLaVA-OneVision-7B at the 10\% budget.
``Adj.'' restricts groups to consecutive frames; ``Any'' permits non-adjacent frames.
``Prev.'' and ``First'' denote group references.
Tokens: percentage retained after folding; Fidelity: representative cosine similarity at equal final width.
VME denotes VideoMME.}
\label{tab:folding}
\small
\setlength{\tabcolsep}{3pt}
\renewcommand{\arraystretch}{1.1}
\begin{tabular}{@{}llrrrrrr@{}}
\toprule
 & & \multicolumn{3}{c}{Tokens (\%) $\downarrow$}
   & \multicolumn{3}{c}{Fidelity $\uparrow$} \\
\cmidrule(lr){3-5}\cmidrule(lr){6-8}
Group & Ref. & LVB & VME & MLVU & LVB & VME & MLVU \\
\midrule
None & --    & 100  & 100  & 100  & 0.766 & 0.756 & 0.757 \\
Adj. & Prev. & 67.0 & 84.5 & 81.7 & 0.830 & 0.791 & 0.797 \\
Adj. & First & 67.8 & 84.7 & 82.0 & 0.828 & 0.790 & 0.796 \\
Any  & First & \textbf{57.5} & \textbf{73.1} & \textbf{72.2}
             & \textbf{0.850} & \textbf{0.810} & \textbf{0.816} \\
\bottomrule
\end{tabular}
\end{table}

\paragraph{Query-guided unfolding.}
At the 10\% budget, query-guided unfolding improves average accuracy over fold-only compression by 0.43 points on LLaVA-OneVision and 0.44 points on Qwen2.5-VL, each across five evaluation sets (Table~\ref{tab:components}, Appendix~\ref{app:unfolding}).
To determine whether these gains depend on the recovered content, we replace the original member features with either equal-norm noise or the corresponding anchor's original features, keeping the replacement procedure unchanged.
For these comparisons, we disable the stopping rule in both the reference and the controls, keeping the replacement count and catch-up procedure fixed.
Both feature substitutions lower average accuracy (Table~\ref{tab:recovery_controls}), showing that recovering the original member features is more effective than reusing anchor features or injecting noise.

\begin{table}[htb]
\centering
\caption{Recovered-content controls on LLaVA-OneVision-7B at the 10\% budget without the stopping rule.
$\Delta$ denotes the five-set average accuracy change relative to recovery from the original member features (points).}
\label{tab:recovery_controls}
\setlength{\tabcolsep}{7pt}
\small
\begin{tabular}{lr}
\toprule
Recovered features & $\Delta$ \\
\midrule
Original member features & -- \\
Equal-norm Gaussian noise & $-0.60$ \\
Anchor's original features & $-0.51$ \\
\bottomrule
\end{tabular}
\end{table}

\begin{figure}[htb]
    \centering
    \includegraphics[width=\linewidth]{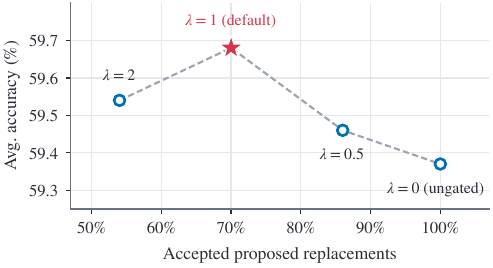}
    \caption{On-demand recovery on LLaVA-OneVision-7B at the 10\% budget.
    Each point is a stopping threshold $\lambda$; $\lambda=0$ accepts all proposed replacements.
    The default $\lambda=1$ attains the highest accuracy while accepting about 70\% of them.}
    \label{fig:recovery_analysis}
\end{figure}

\paragraph{On-demand recovery.}
The stopping rule keeps recovery selective, accepting a replacement only when the recovered feature is expected to receive more attention than the token it replaces.
Across all four budgets and five evaluation sets, it improves average accuracy over unconditional unfolding by 0.23 points ($p=0.008$; Table~\ref{tab:pooled_recovery}).
At the 10\% budget, the break-even threshold $\lambda=1$ attains the highest average accuracy among the tested thresholds while accepting only about 70\% of the proposed replacements (Fig.~\ref{fig:recovery_analysis}).
Controlling the amount of recovery thus reduces catch-up work while preserving more of the existing context.

\paragraph{Cache-assisted catch-up.}
To test whether recovered features benefit from processing through the skipped layers, we remove catch-up from unfolding without the stopping rule and use the saved FLOPs to retain more tokens.
Accuracy drops on all three evaluation sets, by 1.21 points on average (Table~\ref{tab:catchup}).
Retaining more tokens does not compensate for skipping these transformations.
In this ablation, cache-assisted catch-up achieves slightly higher average accuracy than full-prefix recomputation (59.42 vs.\ 59.15), while avoiding recomputation of existing tokens by reusing their cached keys and values.
In our LVB profiling at the 10\% budget, catch-up takes approximately 10~ms, under 2\% of the time to first token (Table~\ref{tab:efficiency}), keeping the added cost of recovery small.

\begin{table}[htb]
\centering
\caption{Catch-up ablations at the 10\% budget without the stopping rule.
The no-catch-up variant reallocates saved FLOPs to additional tokens.}
\label{tab:catchup}
\setlength{\tabcolsep}{3.5pt}
\small
\begin{tabular}{lrrrr}
\toprule
Variant & LVB & VideoMME & MLVU & Avg. \\
\midrule
No catch-up & 56.54 & 56.59 & 61.49 & 58.21 \\
Full-prefix recomputation & 57.44 & \textbf{57.96} & 62.06 & 59.15 \\
Cache-assisted catch-up & \textbf{58.12} & 57.74 & \textbf{62.41} & \textbf{59.42} \\
\bottomrule
\end{tabular}
\end{table}

\section{Conclusion}
\label{sec:conclusion}

We presented \ours{}, a training-free
fold-then-unfold framework that makes early
visual token compression revisable.
Redundancy-aware folding reduces cross-frame
redundancy while preserving access to the
original features.
Query-guided unfolding then selectively restores
question-relevant features at an intermediate
decoder layer without increasing the active
visual-token count.
Cache-assisted catch-up brings the recovered
tokens to the current decoder depth using
cached keys and values, avoiding recomputation
of the existing sequence.
Experiments across four video understanding
benchmarks on LLaVA-OneVision and Qwen2.5-VL
show that \ours{} outperforms strong training-free
baselines at matched FLOPs.
At a 10\% visual-token prefilling FLOPs budget
on LLaVA-OneVision, it retains 99.8\% of the
uncompressed average accuracy while reducing
the visual KV cache by $9.3\times$.
On LongVideoBench, it surpasses the uncompressed
model using 9.4\% of the visual-token prefilling
FLOPs, with a $2.33\times$ speedup in time to
first token.
These results demonstrate that early compression
decisions can be revisited to recover
question-relevant evidence while retaining
the efficiency benefits of a compact
visual sequence.

\paragraph{Limitations.}
As a training-free method, \ours{} relies
on the visual representations and attention
signals of the underlying Video LLM.
Jointly optimizing folding and unfolding
with the backbone is a promising direction
for future work.

{
    \small
    \bibliographystyle{ieeenat_fullname}
    \bibliography{main}
}

\end{document}